\documentclass[10pt,twocolumn,letterpaper]{article}

\usepackage[pagenumbers]{cvpr}

\definecolor{arxivblue}{rgb}{0.21,0.49,0.74}
\usepackage[pagebackref,breaklinks,colorlinks,allcolors=arxivblue]{hyperref}

\usepackage{xspace}
\newcommand{\bench}{DrstiBench\xspace}
\usepackage{booktabs}
\usepackage{graphicx}
\usepackage{caption}

\title{\bench: Right Look, Wrong Word\\ Does Readout Break Attribute Binding in Crowded Scenes?}

\author{Anupam Rawat \quad Aman Verma \quad Biplab Banerjee \quad Subhasis Chaudhuri\\
Indian Institute of Technology Bombay\\
{\tt\small \{anupam.rawat, 22b3929, bbanerjee\}@iitb.ac.in, sc@ee.iitb.ac.in}
}

\begin{document}
\twocolumn[{%
\renewcommand\twocolumn[1][]{#1}%
\maketitle
\begin{center}
    \centering
    \captionsetup{type=figure}
    \includegraphics[width=\textwidth]{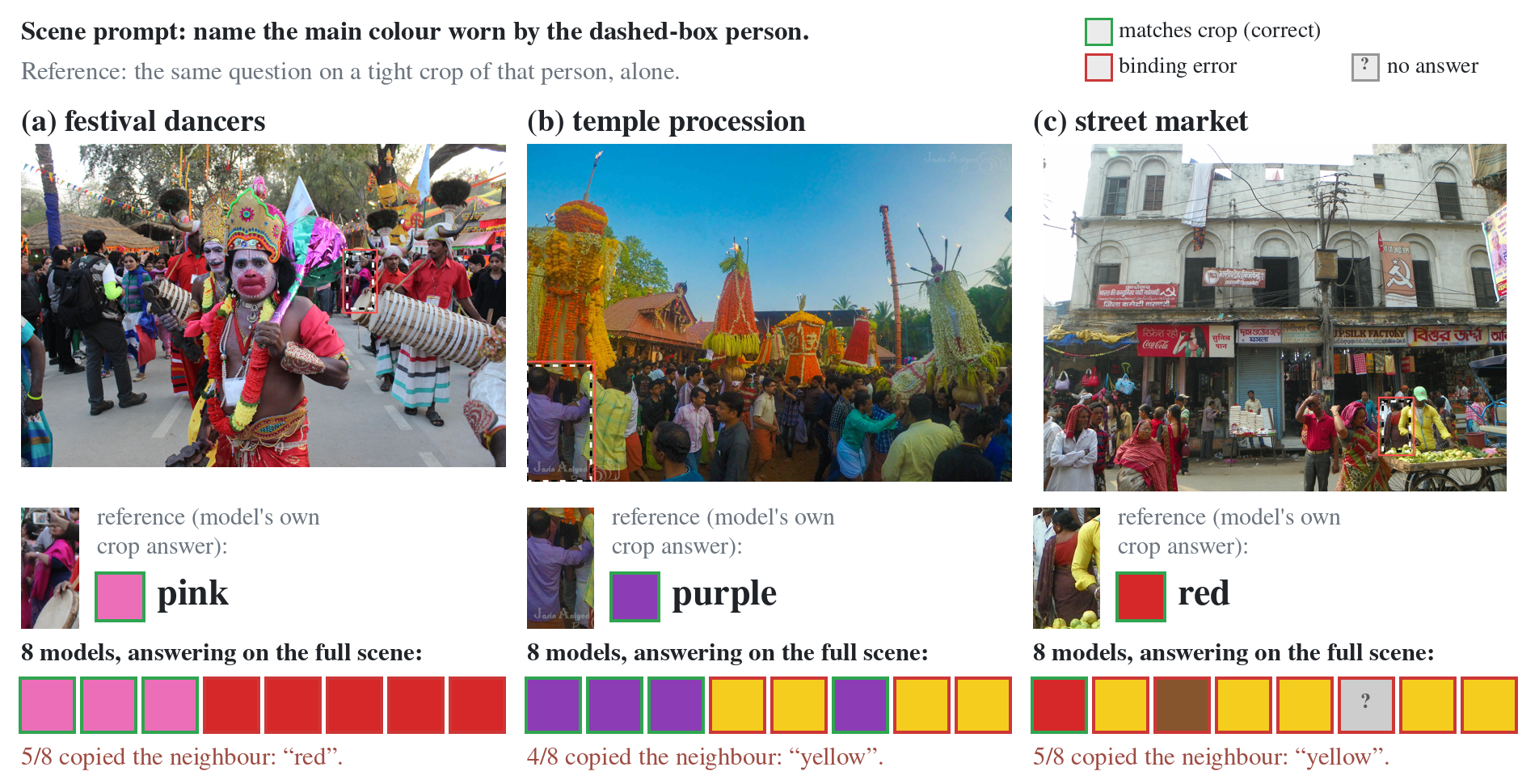}
    \captionof{figure}{\textbf{Attribute misbinding in \bench.} Each target is outlined with a
    black-and-white dashed box and the model is asked for its upper-body clothing
    colour (top). The \emph{crop} answer, the same question on a tight crop of that
    person alone, is the reference (left swatch, green outline). In the full scene,
    most models instead report the colour of an \emph{adjacent same-class neighbour}
    (chips: the evaluated models' scene answers; green outline matches the
    reference, red is a binding error, ``?'' is a non-answer). The reported colour is
    a real attribute in the image, copied from the wrong instance, not an invented
    one. Examples span festival, procession, and street-market scenes.}
    \label{fig:examples}
\end{center}%
\vspace{0.5em}
}]

\begin{abstract}
When an image contains several similar-looking instances of one class (a row of
vendors, a procession of drummers, a shelf of idols) and a model is asked about
\emph{one} of them, it frequently answers with a property that belongs to a
\emph{different} instance. We call this \emph{attribute misbinding}, and argue it
is distinct from, and not separated out by, standard accuracy. We introduce \bench, a
diagnostic benchmark built from \textbf{469} redistributable Creative-Commons images of
dense, culturally rich crowd scenes, each containing $\geq 6$ individually
localizable, attribute-varied instances of one class. Unlike prior
dense-misbinding benchmarks built on short, ordered rows of three to six instances
with human labels, \bench targets natural, unordered crowds with a median of twelve
and up to more than twenty same-class instances, and needs no per-instance
annotation. The core idea is a \emph{self-referential} protocol: the reference answer for a localized target is
the model's \emph{own} answer when the same instance is shown in isolation, so a
disagreement between the in-scene answer and the in-crop answer is a binding
failure by construction and requires \emph{no human attribute labels}. Across
\textbf{10} open vision--language models spanning 7B--34B and four model families,
binding error on unambiguous targets ranges from \textbf{9\%} to \textbf{55\%},
rises with crowd density, and, in nine of ten models, \textbf{77--91\%} of errors
copy an attribute from another instance in the same image. The failure does
\emph{not track parameter count}: a 34B model is the weakest binder while a 9B
model ties for the best, so the effect is not explained by scale alone. It also
generalizes beyond colour: the same protocol on garment type, pattern, and action,
and on model-authored questions, reproduces the effect with similarly high
cross-instance copying. Finally,
an attention analysis shows that on misbindings the model's visual attention still
lands on the correct target rather than the source, so the failure is at
\emph{readout}, not visual routing, and a label-free \textbf{LoRA readout adapter}
reduces held-out binding error (against the consensus reference) from \textbf{45.9\%} to \textbf{16.5\%},
so \bench goes beyond diagnosis to localize the failure and reduce it. Our dataset
manifest, download script, and evaluation code are available at
\url{https://github.com/NoviceCoderInfinity/DrstiBench} and
\url{https://huggingface.co/datasets/Anupam-Rawat-IITB/DrstiBench}.
\end{abstract}

\section{Introduction}
\label{sec:intro}

Modern vision--language models (VLMs) answer most questions about a photograph
correctly. Yet a specific, reproducible failure persists even in otherwise-accurate
models: when a scene contains several instances of the same class that
differ only in some attribute, and the question singles out one of them, the model
often reports an attribute that belongs to a \emph{different} instance. The answer
is wrong in a particular way: it is not a hallucination of
a nonexistent property, but a \emph{mis-assignment} of a real property observed
elsewhere in the image. We call this \emph{attribute misbinding} (\cref{fig:examples}).

This failure hides from standard evaluation. Aggregate accuracy on standard
multimodal benchmarks~\cite{vqav2,mmbench,mmmu,mme} folds it into a generic error
bar, and most VQA benchmarks either contain few same-class groups or do not control
which instance a question refers to~\cite{gqa,visualgenome}. The diagnostic quantity is not whether the
answer is wrong, but \emph{which instance the wrong answer was copied from}. That
requires (i) images with multiple individually referable, attribute-varied
instances~\cite{referitgame,refcoco,clevr}, and (ii) a reference for each instance
that is not itself contaminated by the surrounding scene.

We address both with \bench. For (i), we harvest dense, culturally rich crowd
scenes (festival processions, idol-shop displays, costumed dance troupes, market
stalls) from Wikimedia Commons under redistributable licenses, and keep only
images with at least six individually localizable instances of one class whose
target attribute (here, upper-body clothing colour) \emph{varies} across instances.
For (ii), we use a \emph{self-referential} protocol: we ask the model the same
question about each target twice: once on a tight crop of that instance alone, and
once on the full scene with the instance outlined, then treat the crop answer as
the reference. A scene-vs-crop disagreement is then a binding failure
\emph{by that model's own standard}, needing no human attribute annotation
(\cref{fig:examples}). This
sidesteps the annotation bottleneck that limits most diagnostic datasets and lets
the benchmark scale with the image pool rather than with labeling effort.

On top of the binding-error rate, \bench measures the \emph{mechanism}: for every
error we record whether the reported attribute matches another instance in the
image (source attribution) and whether that source is the spatially adjacent
neighbour (adjacency); we inject true sentences about different referents to
separate language-side priming from instance-directed steering; and we stratify by
group size. Finally, an attention analysis asks \emph{where} the model was looking when
it misbound, and a language-side LoRA adapter tests whether fixing readout alone
recovers binding.

The closest prior benchmark, InstaBind-Lite~\cite{xu2026instabind}, measures
misbinding in short ordered rows (74\% of its groups have three instances) with
human per-instance labels, and stops at diagnosis. \bench extends the measurement
to the dense, unordered regime where misbinding is most severe, removes the need
for labels, and adds a mechanism and a fix.

In summary, our contributions are:
\begin{itemize}\itemsep0.1em
\item \textbf{A label-free, self-referential protocol} for attribute misbinding
that scales to dense, unordered crowds ($\geq$6 and up to 20+ instances; 5{,}304
targets), built on each model's own crop answer as reference.
\item \textbf{\bench}, a benchmark of \textbf{469} redistributable crowd-scene images
with $\geq 6$ attribute-varied instances each, released as a provenance manifest.
\item \textbf{A mechanistic finding}: across \textbf{10} VLMs (7B--34B, four
families), misbindings copy from other instances $77$--$91\%$ of the time in nine of
ten models ($61\%$ in the tenth), and the same effect reproduces on garment type,
pattern, action, and model-authored questions; yet attention on
misbindings remains on the correct target, locating the failure at readout rather
than visual routing. The effect does not track parameter count: the largest model
is the weakest binder.
\item \textbf{A readout fix}: a label-free LoRA on the language side alone, with the
vision tower frozen, cuts Qwen2.5-VL-7B's binding error from $45.9\%$ to
$16.5\%$ on held-out images, consistent with the readout diagnosis and requiring no
new annotation.
\end{itemize}

\section{Related Work}
\label{sec:related}

\paragraph{Compositional and relational evaluation of VLMs.}
A line of work shows that vision--language models behave partly like
bag-of-words, struggling to bind attributes to the correct object or to respect
relations and word order~\cite{thrush2022winoground,yuksekgonul2023aro,sugarcrepe,valse,crepe}. These
studies largely use synthetic or caption-matching setups with two candidate
captions. \bench differs in three ways: it operates on \emph{natural, dense}
scenes with many same-class distractors; it asks an open attribute question about
a \emph{spatially localized} target rather than scoring caption pairs; and it
attributes each error to a specific competing instance.

\paragraph{Object hallucination.}
Object-hallucination benchmarks ask whether a model asserts the presence of
absent objects~\cite{li2023pope,chair,hallusionbench}. Misbinding is a complementary failure: the
reported property exists in the image, but is assigned to the wrong instance of a
present class. Accuracy- and presence-based metrics do not separate the two.

\paragraph{Dense same-class misbinding.}
InstaBind-Lite~\cite{xu2026instabind} first isolated dense same-class attribute
misbinding and showed that transferred colours tend to come from adjacent
instances. Its design targets short, ordered rows: 3--6 instances per group (74\%
of groups have three), curated for clear order and low ambiguity, with 44\% of
images drawn from COCO, GQA and VAW, and human per-instance colour labels. \bench
pushes into the regime where binding is hardest and least studied: natural,
unordered crowds with at least six and often more than twenty same-class instances
(median $\approx$12), drawn fresh from Wikimedia Commons with per-image provenance
rather than from datasets common in VLM training. Our label-free, self-referential
reference removes per-instance annotation, which lets us score 5{,}304 targets
across ten models and four attributes, including action, and supports two
contributions InstaBind-Lite does not attempt: an attention-level localization of
the failure at readout, and a trained, label-free fix that cuts held-out binding
error from $45.9\%$ to $16.5\%$, where prompting and crop interventions ``help
selected models but are not universal remedies''~\cite{xu2026instabind}.

\paragraph{The binding problem.}
The difficulty of correctly associating features with the entities that carry
them is a classical question in
perception~\cite{treisman1996binding,treisman1980,treisman1982}, and visual
crowding sharpens it as scenes grow dense~\cite{crowding}. Recent
analyses ask whether neural models face an analogous
bottleneck~\cite{greff2020binding,campbell2024binding}. We contribute a
\emph{measurement}: on natural crowds, where the competing instance is explicit,
we can read off not just that binding fails but which instance the attribute was
taken from.

\paragraph{Vision--language models evaluated.}
We study ten open checkpoints spanning four families: Qwen2.5-VL-7B~\cite{qwen25vl},
Qwen3-VL-8B and -32B~\cite{qwen3vl}, Qwen3.5-9B~\cite{qwen35} and
Qwen3.8-27B~\cite{qwen38} (the Qwen line); InternVL3.5-8B~\cite{internvl35};
LLaVA-OneVision-7B~\cite{llavaov} and LLaVA-1.6-34B~\cite{llava16}; and Gemma-4-12B
and -31B~\cite{gemma4}. They span 7B--34B scale across four
families; citations point to each model's reference report.

\section{The \bench Task and Benchmark}
\label{sec:benchmark}

\subsection{Task design and the self-referential reference}
\label{sec:selfref}
For each retained target instance $B$ we construct two Phase-1 items that ask the
\emph{same} closed-vocabulary question:
\begin{itemize}\itemsep0.1em
\item \textbf{crop:} a tight crop of $B$ alone. ``This image shows one person.
What is the main colour of the clothing on their upper body? Answer with exactly
one word from: red, \dots, grey.''
\item \textbf{scene:} the full image with $B$ outlined by a dashed box, asking the
same question about ``that person.''
\end{itemize}
The crop answer is the \textbf{reference}. A scene answer that differs from the
model's own crop answer is a \emph{binding error} by that model's own standard:
the model can name the colour in isolation but mis-assigns it in context. No human
colour labels are needed, so coverage scales with the image pool.

A \textbf{clean} subset is defined by cross-model agreement: an instance is clean
when the \emph{original eight} models return the same colour on its crop, a
definition held fixed as the two later checkpoints were added. On clean instances
the garment colour is unambiguous, so a scene disagreement is binding rather than
perceptual difficulty, and no human adjudication is required.

\subsection{Phase-2 steering items}
To test whether misattributed \emph{language} pulls the answer, we form pairs: a
target $B$ and a non-adjacent partner $A$ whose crop colour all models agree on and
differs from $B$'s. Both are outlined and labeled 1 and 2, and the question about
person~1 is prefixed with one of four conditions: \textsc{none};
\textsc{text\_target} (a true sentence about $B$); \textsc{text\_other} (a true
sentence about $A$); \textsc{text\_foreign} (a true sentence about a person in a
different photo). The partner constraint keeps every injected sentence
\emph{true}, so this measures steering, not susceptibility to a false premise.

\subsection{Metrics}
\label{sec:metrics}
Let the target be $B$ with reference colour $c_B$ (the model's crop answer) and
scene answer $\hat c$.

\paragraph{Binding error.} The fraction of targets with $\hat c \neq c_B$,
reported on all instances and on the clean subset (\emph{bind-err-clean}, our
headline number). The crop reference is trustworthy precisely where we score it:
independent models agree on the isolated-crop attribute $80.4\%$ of the time
pairwise, and the clean subset is restricted to the $53.8\%$ of instances on which
the original eight models agree \emph{unanimously}. A scene disagreement on that subset
therefore reflects binding under load, not an uncertain reference.

\paragraph{Source attribution.} Among errors, the fraction whose reported colour
$\hat c$ matches the crop colour of \emph{some other} instance in the same image.
A high value means errors are \emph{copied} from a present instance rather than
invented. We report a chance baseline (\emph{null}) that a random wrong colour from
the closed list coincides with some other instance by luck.

\paragraph{Adjacency.} Among copied errors, the fraction whose source is the
spatially nearest neighbour (left/right in the $x$-ordering).

\paragraph{Steering (Phase~2).} The share of answers equal to partner $A$'s colour
under each condition. The \emph{shift} is
$P(\hat c = c_A \mid \textsc{text\_other}) - P(\hat c = c_A \mid \textsc{none})$;
the \emph{corrected shift} subtracts the \textsc{text\_foreign} effect, isolating
the pull of a true sentence about the \emph{wrong in-image instance} from a
generic prior-colour effect.

\paragraph{Image-clustered confidence intervals.}
Instances from one image are correlated (shared scene, lighting), so
treating them as independent understates uncertainty. We report 95\% bootstrap
intervals~\cite{efron1993} that \textbf{resample images}, not
instances~\cite{field2007}. On our current data these
intervals are on average $1.23\times$ wider than instance-level intervals, and for
the most image-clustered model substantially wider, so we adopt image clustering
throughout. We additionally cap targets at $16$ per image for the reported
binding metric; this barely moves point estimates (median instances/image
$\approx 12$) but decorrelates cells.

\section{Building \bench}
\label{sec:building}

\subsection{Images and sourcing}
We build \bench from Wikimedia Commons~\cite{wikicommons}, which supplies dense,
culturally rich crowd scenes under redistributable Creative Commons
licenses~\cite{cclicenses}. From $132$ Commons categories we
harvested $20{,}896$ candidate images and record, per image, a provenance
tuple~\cite{datasheets}: file identifier, SHA-256~\cite{sha256} of the pixels, byte size, fetch timestamp, source
and description URLs, title, license and license URL, author, harvest category,
and resolution. Because Commons files can be overwritten or deleted, the SHA-256
lets a third party verify they obtained the same pixels we annotated. The license
mix is $94\%$ CC BY-SA, $4\%$ CC BY, and $1\%$ CC0/public-domain; we therefore distribute the
dataset as a \emph{manifest plus download script} (URLs, licenses, attribution,
and our annotations) rather than redistributing pixels, following
large image--text releases that distribute URLs and
metadata~\cite{laion5b,cc3m}.

\subsection{Usability rule}
An image is usable iff it contains \textbf{$\geq 3$ instances of one class}
(we use $\geq 6$ in practice), each \textbf{individually localizable}, and with
the \textbf{target attribute varying across them}. Uniform appearance is fatal: a
row of people in identical dress forms a same-class group with nothing to
misbind. We instantiate the target attribute as \emph{upper-body clothing colour},
chosen from a closed 11-colour list, because it is visually unambiguous on a clean
crop yet easily confusable across neighbours in a dense scene.

\subsection{Instances and candidate selection}
We detect people with an open-vocabulary detector, Grounding
DINO~\cite{gdino}, merge \texttt{person}/\texttt{man}/\texttt{woman} labels, and apply
non-maximum suppression~\cite{nms} and occlusion filtering so that every retained
instance can be cropped cleanly (a crop is the reference, so an occluded crop is
unusable); dense crowds with heavy occlusion are a known detection
challenge~\cite{crowdhuman}.
Boxes are stored in native pixels. Images are binned by group size
(\textbf{6--11}, \textbf{12--19}, \textbf{20+}). Candidates are ranked by a
usability score and rendered as numbered review sheets for a fast human
keep/reject pass that enforces the attribute-variation rule, the one property no
automatic signal captures. Of the $20{,}896$ harvested candidates, $469$ images
pass this pass together with the usability rule and constitute the \emph{evaluated
benchmark}; we nonetheless release the full $20{,}896$-image provenance manifest, so
the pool can be re-filtered or extended without re-harvesting.

\section{Experiments}
\label{sec:experiments}

\subsection{Evaluations}
\paragraph{Models.} We evaluate \textbf{10} open VLMs: Qwen2.5-VL-7B,
Qwen3-VL-8B/32B, Qwen3.5-9B, Qwen3.8-27B, InternVL3.5-8B, Gemma-4-12B/31B,
LLaVA-OneVision-7B, and LLaVA-1.6-34B, spanning 7B--34B and four model families.
All are run offline with identical prompts; the reference for
every target is that model's own crop answer (\cref{sec:selfref}).

\paragraph{Setup.} We evaluate on \textbf{5{,}304} target instances from
\textbf{469} images (\textbf{3{,}009} on the clean, cross-model-unanimous subset),
at long side 1792\,px with greedy decoding, on NVIDIA A40 and A100-class GPUs in
bfloat16. All intervals are image-clustered (\cref{sec:metrics}). As a robustness
check, the 469 images were accrued in two batches (294, then 175): every model's binding
error moves by $\leq 0.5$ points between the
two pools while the intervals tighten, so the measurement is stable under image
resampling rather than specific to one draw.

\begin{table}[t]
\centering
\small
\setlength{\tabcolsep}{4pt}
\begin{tabular}{lrccc}
\toprule
Model & \#P & bind-err$_\text{clean}$ & src\% & adj\% \\
\midrule
Qwen3.8-27B         & 27B & \phantom{0}9.1 \scriptsize[7.9,10.2] & 78 & 47 \\
Qwen3.5-9B          & 9B  & \phantom{0}9.3 \scriptsize[8.2,10.4] & 77 & 49 \\
Qwen3-VL-32B        & 32B & \phantom{0}9.2 \scriptsize[8.1,10.3] & 82 & 40 \\
Qwen3-VL-8B         & 8B  & 18.8 \scriptsize[17.3,20.3]         & 88 & 53 \\
InternVL3.5-8B      & 8B  & 28.7 \scriptsize[26.7,30.8]         & 85 & 45 \\
Gemma-4-31B         & 31B & 33.4 \scriptsize[30.7,36.2]         & 61 & 34 \\
Qwen2.5-VL-7B       & 7B  & 47.2 \scriptsize[44.8,49.4]         & 82 & 45 \\
Gemma-4-12B         & 12B & 47.4 \scriptsize[44.9,49.8]         & 89 & 42 \\
LLaVA-OneVision-7B  & 7B  & 49.6 \scriptsize[47.0,52.1]         & 91 & 41 \\
LLaVA-1.6-34B       & 34B & 54.7 \scriptsize[52.3,57.1]         & 87 & 40 \\
\bottomrule
\end{tabular}
\caption{Binding error on the clean subset (\%), with 95\% image-clustered
intervals, plus the share of errors copied from another instance (src) and the
share of those copied from the adjacent neighbour (adj). $n{=}3{,}009$ clean
instances over 469 images; clean is defined by the original eight models'
crop unanimity, held fixed as later checkpoints were added.}
\label{tab:main}
\end{table}

\subsection{Results}

\paragraph{Binding error varies widely and does not track scale.}
On the clean subset, binding error ranges from $9.1\%$ to $54.7\%$
(\cref{tab:main}). It is \emph{not} monotone in parameter count: a 9B model
(Qwen3.5) ties the 27B and 32B leaders at $\approx 9\%$, while the largest model,
the 34B LLaVA-1.6 ($54.7\%$), is the \emph{weakest} binder of all ten and the 31B
Gemma-4 ($33.4\%$) is mid-table. Binding ability thus does not track
parameter count; binding is a distinct capability that varies across model
families and generations rather than with raw size. The
three leaders (Qwen3.8-27B, Qwen3.5-9B, Qwen3-VL-32B) are a statistical tie at
$\approx 9\%$, and every model at $18.8\%$ or above is cleanly separated from them.

\paragraph{Errors are copied, not invented.}
Across models, $77$--$91\%$ of errors report a colour that belongs to
\emph{another} instance in the image, far above the $\sim\!56\%$ chance baseline;
the one exception, Gemma-4-31B at $61\%$, is only marginally above chance. Between
$34\%$ and $53\%$ of these copied errors come from the adjacent neighbour.

\paragraph{Error grows with crowd density.}
Binding error rises from the 6--11 bin to the 20+ bin for the models we break out:
Qwen3-VL-32B $7{\to}9{\to}13\%$, Gemma-4
$25{\to}34{\to}46\%$, and LLaVA-OneVision $45{\to}51{\to}54\%$. More same-class
distractors make binding systematically harder.

\begin{table}[t]
\centering
\small
\setlength{\tabcolsep}{5.5pt}
\begin{tabular}{lrrrr}
\toprule
Model & colour & type & pattern & action \\
\midrule
Qwen3.5-9B          & \phantom{0}9.3 & 15.5 & 11.9 & \phantom{0}5.9 \\
Qwen3-VL-32B        & \phantom{0}9.2 & 11.3 & 11.3 & 11.0 \\
Qwen3-VL-8B         & 18.8 & 19.1 & 19.8 & 13.2 \\
InternVL3.5-8B      & 28.7 & 24.0 & 28.8 & 26.7 \\
Gemma-4-31B         & 33.4 & 14.3 & 23.5 & 10.4 \\
Qwen2.5-VL-7B       & 47.2 & 72.5 & 66.0 & 34.4 \\
Gemma-4-12B         & 47.4 & 42.5 & 34.8 & 31.5 \\
LLaVA-OneVision-7B  & 49.6 & 55.9 & 49.1 & 32.8 \\
LLaVA-1.6-34B       & 54.7 & 74.4 & 44.4 & 36.2 \\
\bottomrule
\end{tabular}
\caption{\textbf{Binding error (\%) by attribute.} Each attribute is scored with the
same self-referential protocol on its own cross-model-unanimous clean subset: colour
reproduced from \cref{tab:main} ($n{=}3{,}009$), garment type ($n{=}1{,}344$), pattern
($n{=}2{,}212$), and action ($n{=}2{,}036$). The ranking is largely preserved across all
four attributes, and even \emph{action}, a verb rather than a surface property, misbinds.
Qwen3.8-27B is omitted here (run on colour only; see \cref{tab:main}).}
\label{tab:attr}
\end{table}

\paragraph{The effect generalizes beyond colour.}
To check that misbinding is not specific to one attribute, we re-run the entire
protocol on a \emph{semantic} attribute, garment type (saree, kurta, shirt,
t-shirt, jacket, dress), using the same self-referential crop reference on the
same images. On the cross-model-unanimous clean subset ($n{=}1{,}344$ instances),
garment-type binding error ranges from $11\%$ (Qwen3-VL-32B) to $74\%$
(LLaVA-1.6-34B), tracks the colour ranking closely (\cref{tab:attr}), and copies the attribute from
another instance $74$--$97\%$ of the time, a comparably high cross-instance copy
rate to colour. The same holds for clothing \emph{pattern}
(plain/striped/checked/floral/printed; $n{=}2{,}212$ clean instances), where binding
error spans $11.3\%$ (Qwen3-VL-32B) to $66.0\%$ (Qwen2.5-VL-7B) with a
$90$--$96\%$ cross-instance copy rate. The identical protocol applied to a \emph{non-appearance} attribute,
the \emph{action} each person is performing (standing, walking, dancing, praying,
drumming, carrying, \dots; $n{=}2{,}036$ clean instances), yields the same misbinding:
error ranges from $6\%$ (Qwen3.5-9B) to $36\%$ (LLaVA-1.6-34B), with $67$--$83\%$ of
errors copied from another person in the scene. Because this attribute is a
\emph{verb} rather than a surface property, the effect cannot be an artifact of the
colour or clothing vocabulary.

\paragraph{Model-authored probes: misbinding survives questions we did not write.}
A residual worry is that our attribute set is hand-picked. We therefore close the
loop with a two-model question pipeline: a generator VLM inspects each crowd and
proposes its own per-image question with a closed, \emph{non-colour} option list,
and a separate overseer model gates every proposal~\cite{llmjudge}, rejecting degenerate questions
(an answer posing as a question, too few options, colour leaking back in) and
capping any single attribute's share. The surviving questions (headwear, action,
hand gesture; \emph{zero} colour) are instantiated per image and run through the
\emph{identical} self-referential protocol. On the cross-model-unanimous clean
subset ($n{=}490$ instances over 65 images), three 8B-class models misbind
$36.1\%$ (Qwen3-VL-8B), $45.9\%$ (InternVL3.5-8B), and $48.7\%$ (Qwen2.5-VL-7B),
each copying another person's attribute $77$--$88\%$ of the time, matching or
exceeding their colour binding error. The effect thus does not depend on our choice
of attribute or phrasing: it persists on questions the models write for themselves.

\paragraph{Steering: priming, not instance-directed misbinding.}
A true sentence about the \emph{target} raises accuracy to near-ceiling for every
model (e.g.\ LLaVA-OneVision $34\!\to\!99\%$, Qwen2.5-VL $49\!\to\!99\%$): models can
bind a statement when it concerns the queried instance. The misattribution probe,
however, \emph{dissociates priming from binding}. A true sentence about the
\emph{other visible instance} barely changes the answer (LLaVA-OneVision rate of
reporting the other colour $23\!\to\!24\%$; accuracy $34\!\to\!30\%$). The \emph{same}
colour introduced as belonging to a \emph{different photo} (foreign) injects it far
more strongly ($23\!\to\!65\%$; accuracy $34\!\to\!16\%$). Mentioned attributes thus
leak into the answer through a language prior that is strongest when the attribute is
\emph{ungrounded}; explicitly grounding it to another on-image instance does not steer
the answer toward that instance and tends to protect against the error (foreign-vs-other
corrected pull $-41$ and $-24$ percentage points for the two models we probe for
steering, LLaVA-OneVision and Qwen2.5-VL, image-clustered).
This locates the effect at language-side \emph{readout}, consistent with the attention
analysis, rather than text redirecting vision to the wrong instance.

\section{Discussion: Where Does Binding Fail?}
\label{sec:analysis}

\paragraph{The failure is at readout, not visual routing.}
A natural hypothesis is that misbinding is a \emph{visual routing} failure: the
model attends to the wrong instance and faithfully reports what it saw there.
Attention is an imperfect proxy for information flow~\cite{jain2019attention,wiegreffe2019attention,abnar2020rollout},
so we read it conservatively. We
test this directly with an attention analysis on the scene items, measuring, at
the layers and heads that drive the answer, how much attention the answer position
places on the target's box, on the source instance's box (when the error is
copied), and on the rest of the image.

\begin{figure}[t]
\centering
\includegraphics[width=\columnwidth]{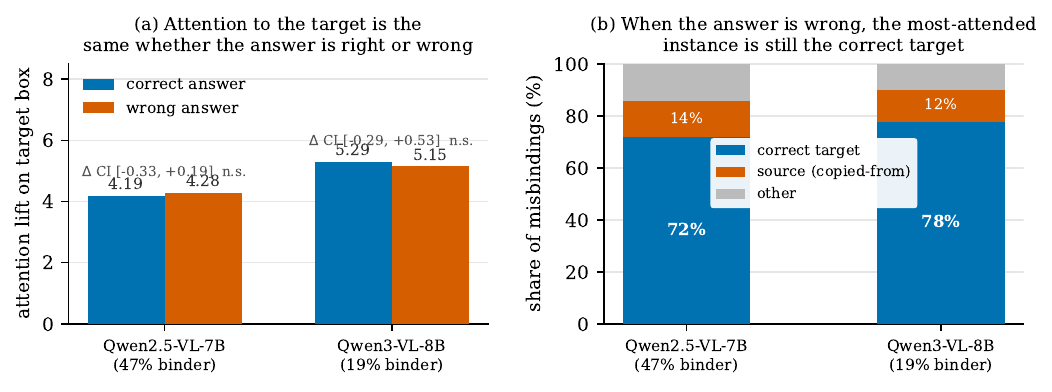}
\caption{\textbf{The failure is at readout, not attention.} (a) Attention lift on the
target instance is the same whether the answer is correct or wrong (the difference's
$95\%$ interval includes zero for both models). (b) On misbindings, the single
most-attended instance is still the \emph{correct} target $72$--$78\%$ of the time, and
the source only $12$--$14\%$. The model attends the right person and reports the
neighbour's attribute.}
\label{fig:attn}
\end{figure}

We find the opposite of the routing hypothesis, consistently across the two models
probed, Qwen2.5-VL-7B and Qwen3-VL-8B, at the top and middle of the error range
($47\%$ and $19\%$ binding error), over $778$ and $330$ misbindings respectively
(\cref{fig:attn}). On
misbindings, the top-attended instance is the \emph{correct target} $72$--$78\%$ of the
time and the source only $12$--$14\%$ of the time; and we detect \emph{no}
difference in the attention ``lift'' on the target region between correct and
incorrect answers: the difference's 95\% interval includes zero for both models
($[-0.33,+0.19]$ and $[-0.29,+0.53]$), though these intervals do not exclude a
small effect. In other
words, the model looks at the right person and still answers with the neighbour's
colour. This echoes reports that MLLMs often attend to the right region yet answer
wrong~\cite{zhang2025look}; we add the source-attribution and interventional
evidence that the mis-selection happens at readout.

This localizes the failure at \textbf{readout}, the stage that converts attended
visual evidence into a committed token, rather than at visual attention: the
detail is present in the image and is attended to; it is mis-selected when the
answer is formed. On the models we probe, this is the benchmark's central finding,
corroborated by the readout fix below, and one that a pure accuracy number cannot
surface.

\begin{figure*}[t]
\centering
\includegraphics[width=\textwidth]{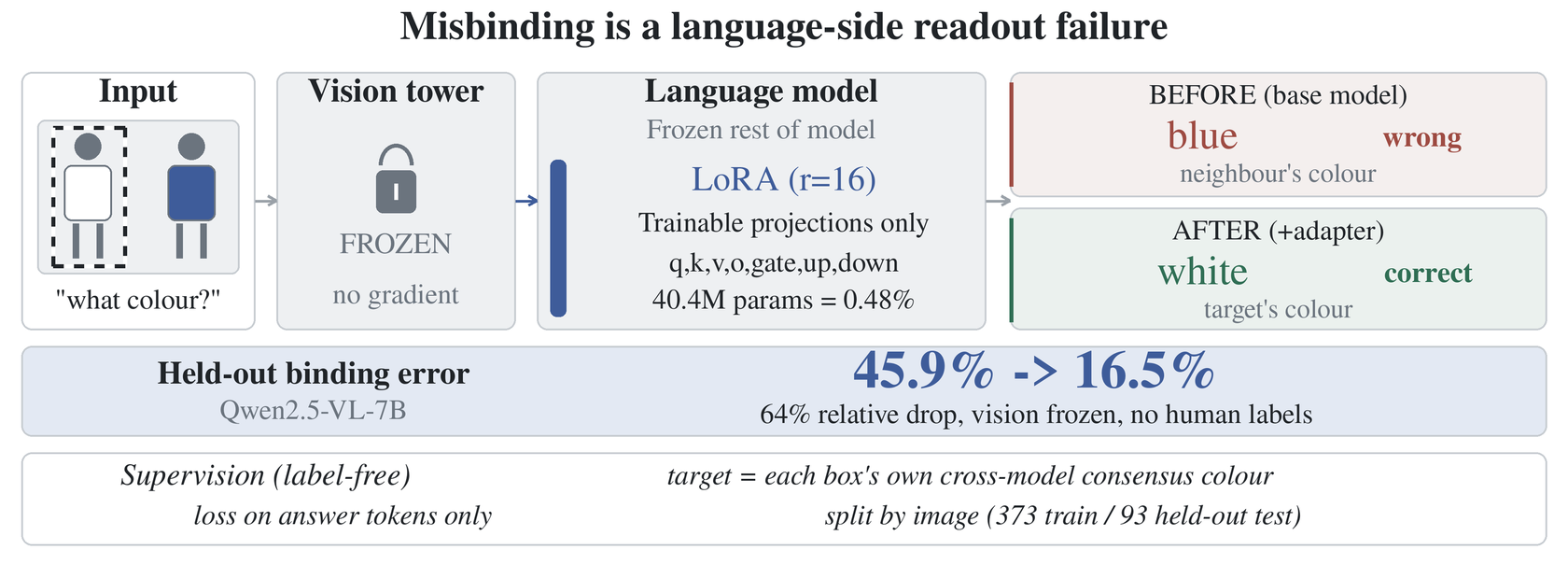}
\caption{The label-free binding adapter. The vision tower is frozen; a LoRA
($r{=}16$, $0.48\%$ of parameters) is trained on the language-model projections only,
supervised by each box's own cross-model consensus colour. Train and test are split
\emph{by image} so no scene is shared across the split.}
\label{fig:method}
\end{figure*}

\paragraph{A readout fix supports the diagnosis.}
\label{sec:adapter}
If misbinding is a readout failure rather than a visual one, then a small
language-side intervention should recover binding \emph{without changing what the
model sees}. We test this with a \textbf{label-free binding adapter}
(\cref{fig:method}): we freeze the vision tower and train a
LoRA~\cite{lora} on the
language-model projections only, supervised by the same self-referential
clean-consensus colours used by our metric, so the fix introduces \emph{no human
attribute labels}. Training and evaluation are split by image into $373$ train and $93$ held-out
($466$ clean images), and the loss is placed on the answer tokens alone.

Applied to Qwen2.5-VL-7B, one of the weakest binders ($47.2\%$, \cref{tab:main}), the adapter cuts binding error on
\emph{held-out images} from $45.9\%$ to $16.5\%$ (a $29.4$-point, $64\%$ relative
reduction, matched long side). Held-out binding error here is scored against the \emph{fixed} cross-model
consensus reference, not the adapted model's own (now shifted) crop answer, so the
adapter cannot satisfy the metric by moving both; we do not separately measure
whether general VQA ability is retained, which we leave to future work. The gain is
not a majority-colour shortcut: per-colour accuracy rises for \emph{every} colour,
and most for the rare ones (grey $10\!\to\!50$, green $25\!\to\!61$, brown
$28\!\to\!61$, pink $33\!\to\!70$), while the answer distribution stays diverse.
Because the vision tower was never updated, no new visual features were learned; the
gain comes entirely from language-side adaptation. This is consistent with the
readout account, and is a practical, annotation-free recipe for hardening a deployed
VLM against misbinding.

\paragraph{Limitations.}
\bench covers four attributes (colour, garment type, pattern, action) in
culturally rich public scenes (festivals, processions, markets); extending it to
other crowd domains such as sports and transit needs only new imagery, since the
protocol is label-free. The self-referential reference measures binding relative
to each model's own perception, which isolates binding from recognition, and we
pair it with the cross-model clean subset so the reference itself is unambiguous.
The attention analysis covers two Qwen-family models, and the adapter is trained
and evaluated on colour; broadening both is straightforward with the released
code. A LoRA on the language-model projections can also reweight the language
model's attention over image tokens, so ``vision frozen'' means no vision-encoder
update, not that the model's use of visual evidence is wholly unchanged. Finally,
the scene item marks the target with a box; attention on the correct target
indicates that the marker is resolved, and alternative visual
prompts~\cite{setofmark,vipllava,redcircle} offer a complementary control.

\section{Conclusion}
\label{sec:conclusion}

Does readout, not vision, break attribute binding in crowded scenes? Across ten
open models and crowds far denser than prior benchmarks, dense same-class scenes
induce attribute misbinding at rates from $9\%$ to $55\%$, and the wrong answer is
usually a real attribute copied from another instance in the same image. The break
is not perceptual: on misbindings the model's visual attention still lands on the
correct target (the \emph{right look}), yet it commits to a neighbour's attribute
(the \emph{wrong word}); a language-side LoRA, trained with the vision tower
frozen and with no human labels, cuts the error by nearly two-thirds. The failure
is thus in the readout, the binding step that converts attended evidence into a
committed token, not in the looking. It does not track parameter count (the
largest model is the weakest binder), carries over from colour to garment type,
pattern, and action, and is not separated out by aggregate accuracy. \bench
isolates it, attributes each error to its source instance, and, because the
reference is the model's own crop answer, scales with images rather than
annotation. We release the benchmark as a provenance manifest and download script
together with all code, and hope the self-referential, label-free recipe is reused
to audit binding wherever VLMs are deployed on crowded, real-world scenes.

{
    \small
    \bibliographystyle{ieeenat_fullname}
    \bibliography{main}
}

\end{document}